\documentclass[letterpaper,journal]{IEEEtran}
\usepackage{amsmath,amsfonts}
\usepackage{algorithmic}
\usepackage{algorithm}
\usepackage{array}
\usepackage{booktabs}
\usepackage{multirow}
\usepackage[caption=false,font=normalsize,labelfont=sf,textfont=sf]{subfig}
\usepackage{textcomp}
\usepackage{stfloats}
\usepackage{url}
\usepackage{verbatim}
\usepackage{graphicx}
\usepackage{cite}
\usepackage{tikz}
\usetikzlibrary{arrows.meta,positioning,fit,calc,shapes.geometric}
\usepackage[table]{xcolor}
\definecolor{rfblue}{RGB}{49,104,142}
\definecolor{rfgreen}{RGB}{53,142,94}
\definecolor{rforange}{RGB}{220,125,52}
\definecolor{rflightblue}{RGB}{232,240,247}
\definecolor{rflightgreen}{RGB}{232,244,237}
\definecolor{rflightorange}{RGB}{252,240,228}
\begin{document}

\title{RF-Repair: Evidence-Qualified Soft Installation for WiFi CSI Human Activity Recognition}

\author{Yangyang Gu, Zhixiang He, Meng Jia, Kun He, Jing Chen, and Cong Wu%
\thanks{Yangyang Gu, Zhixiang He, Meng Jia, Kun He, Jing Chen, and Cong Wu are with the School of Cyber Science and Engineering, Wuhan University, Wuhan, China (e-mail: guyangyang, zhixianghe, jiameng, hekun, chenjing, cnacwu@whu.edu.cn).}%
}

\markboth{IEEE Transactions on Mobile Computing,~Vol.~XX, No.~XX, 202X}%
{Yangyang Gu \MakeLowercase{\textit{et al.}}: RF-Repair}

\maketitle

\begin{abstract}
Persistent WiFi channel state information (CSI)-based human activity recognition (HAR) services encounter propagation, user, and hardware shifts throughout their operational lifetime. Adaptation produces a candidate model, but deployment still requires a separate decision about how strongly that candidate should enter the maintained service. We present RF-Repair, an evidence-qualified soft-installation controller that extends binary checkpoint replacement to discrete probability-mixture actions. It qualifies actions using shifted-domain and retained-service evidence, adjusts candidate contribution according to installation evidence strength, and offers two application operating modes. Conservative mode reduces observed harmful deployment units while preserving the binary acceptance boundary. Expansion mode admits eligible partial actions beyond that boundary to improve intervention coverage. We evaluate 224 candidate-matched maintenance episodes across six WiFi CSI HAR dataset--shift axes and 46 independent deployment units. Conservative preserves the binary policy's 0.581 axis-balanced coverage while recording eight rather than ten harmful units, with mean deployed gain of +0.076 versus +0.082. Expansion raises coverage from 0.581 to 0.714 and obtains +0.078 gain, with 11 harmful units. RF-Repair thus provides evidence-controlled deployment choices that binary replacement cannot express, with explicit utility, risk, and serving-cost trade-offs.
\end{abstract}


\section{Introduction}
\IEEEPARstart{W}{iFi} channel state information (CSI)-based human activity recognition (HAR) provides device-free perception through the interaction between human motion and radio propagation. Commodity systems support activity and gesture recognition, passive tracking, and cross-domain sensing without cameras or dedicated wearables \cite{pu2013wisee,wang2015carm,qian2017widar,zheng2019widar3,wang2024airfi}. This sensing mechanism also couples prediction quality to room geometry, users, receiver placement, and wireless hardware \cite{ma2019wificsisurvey,liu2020wirelesssurvey,miao2025wifiharsurvey}. A persistent service therefore evolves through recurring maintenance events as its physical deployment changes.

This lifecycle is becoming a practical mobile-computing concern. IEEE 802.11bf-2025 establishes standardized WLAN sensing capabilities \cite{ieee80211bf2025}. Real-world home-health studies report distribution changes across residents, environments, and system configurations \cite{monjur2024datadynamics}. Industry-scale deployments identify hardware diversity and uncontrolled homes as central operating conditions \cite{zhu2025millions}. Once monitoring or an operator identifies a deployment change, the service enters a maintenance cycle. It collects a bounded calibration batch, uses part of that batch to adapt the maintained predictor into a candidate, and must then decide how the candidate should enter the running service. This final decision is made before future target outcomes are available and under finite labeling and computation budgets. It must balance improvement under the changed condition against preservation of behavior that the service already supports.

Existing work addresses important stages of this maintenance cycle. Environment monitoring identifies when maintenance should begin \cite{yan2026freeenv}. Representation learning and domain generalization improve robustness before a change, while AirFi, CARING, federated hypothesis transfer, meta-learning, and motion-centric representations address environment, user, and device variation \cite{wang2024airfi,li2024caring,li2024federatedhar,ma2020metalearning,chen2023crossdomain,zhou2025dgsense}. Test-time adaptation refines a model from target batches. EATA filters samples and constrains forgetting, SimATTA and EATTA acquire sparse labels, and HILTTA uses human feedback for model selection and regularization \cite{niu2022eata,gui2024simatta,li2024hiltta,wang2025eatta}. TTAB further demonstrates the importance of model selection, batch order, and shift type \cite{zhao2023ttab}. These methods improve change detection, candidate construction, or candidate selection. Their output, however, is still a model candidate. The running service requires a separate post-adaptation policy that evaluates whether the available evidence supports deployment, protects previously supported conditions, and determines the strength of the resulting intervention.

To provide this missing post-adaptation policy, we propose RF-Repair as an evidence-qualified deployment controller. Let the bounded calibration batch be split into adaptation data and a labeled installation partition that is not used to fit the candidate. The installation partition estimates improvement under the changed condition, while separate retained-service data measure compatibility with previously supported behavior. Binary rollout uses this evidence to choose only between retaining the maintained model and installing the complete candidate. 
This all-or-nothing action can leave a useful partial candidate contribution unused, while complete replacement can be stronger than the available evidence warrants. RF-Repair therefore treats candidate contribution as an explicit probability-mixture action $\lambda$. Zero retains the maintained predictor, one installs the complete candidate, and intermediate values combine their class-probability outputs to form bounded partial interventions. 
The deployment problem becomes structured action control: determine which nonzero actions satisfy the installation and retention conditions, use evidence strength to choose an intervention strength, and apply an application-level preference to select the final operating point.

We formulate each maintenance episode around four distinct evidence roles. 
Adaptation evidence constructs the candidate. Installation evidence measures shifted-domain improvement without fitting the candidate. 
Retained-service evidence constrains compatibility with supported behavior. 
Held-out target evidence evaluates the selected action after the controller decision. 
RF-Repair then organizes deployment into three layers. 
\textit{Eligibility} constructs the feasible nonzero action set from installation and retained-service conditions. 
\textit{Evidence-strength} control chooses between a fully supported candidate and the smallest eligible intervention. 
A protocol-fixed \textit{operating mode} determines whether partial actions may cross the binary acceptance boundary. 
When no nonzero action qualifies, the maintained model remains in service and the failed evidence condition is recorded for the maintenance process. 
This separation makes each installation decision auditable and includes binary replacement as the exact $\{0,1\}$ special case.

Because RF-Repair selects one installation action for one maintenance episode, the evaluation uses the same episode structure as its basic comparison. Public CSI datasets, however, contain repeated recordings from the same participant, environment, subject, or receiver configuration, and their numbers of episodes differ substantially. Counting every episode as an independent result would overemphasize repeated conditions and larger datasets. We therefore use a three-level evaluation hierarchy. Each public dataset is first reorganized into candidate-matched maintenance episodes with the same maintained model, adapted candidate, installation evidence, retained-service evidence, and held-out target partition for every policy. Episodes that share the same source of deployment variation are then grouped into an independent unit, so repeated observations are summarized before cross-unit comparison. Finally, each dataset--shift pairing forms an evaluation axis with one episode-construction protocol and one independent-unit definition. Unit-level results are aggregated within an axis, and all axes receive equal weight so that no dataset dominates the overall result.

Applying this hierarchy to five public datasets produces six complementary shift axes.
Together they provide 224 maintenance episodes in 46 independent units. 
Across the public-data evaluation, we summarize each policy by its deployed utility, intervention coverage, harmful-unit rate, latency, and model size. This vector defines its \emph{deployment operating point}.
In addition to the public datasets, we test RF-Repair on CSI data collected with our own ESP32-S3 setup during three maintenance events involving a change in receiver geometry. All three events were recorded for the same participant, room, and day, so we report them as a separate deployment case study rather than counting them among the 46 independent units in the public-data analysis.

The main contributions are:
\begin{itemize}
    \item \textbf{Deployment-strength formulation.} We formulate post-adaptation maintenance as evidence-qualified soft installation. Candidate construction and candidate contribution to the maintained service become separate design decisions.
    \item \textbf{Factorized action controller.} We separate feasible-action construction, evidence-strength-dependent intervention, and application operating preference. This structure yields Conservative and Expansion modes and includes binary replacement as an exact special case.
    \item \textbf{Auditable evidence interface.} We assign unique roles to adaptation, installation, retained-service, and target evidence. Each episode records the full action table, so the same controller can operate across model families and shift types.
    \item \textbf{Matched multi-axis evaluation.} Across 224 episodes, six dataset--shift axes, and 46 independent units, Conservative preserves the binary policy's 0.581 coverage while recording eight rather than ten harmful independent units. Expansion raises coverage to 0.714 and has positive gain point estimates on all six axes. Candidate-matched comparisons quantify the accompanying utility and serving-cost trade-offs, while a common-tolerance replay shows how the modes change as the retained-service budget varies.
\end{itemize}

\section{Problem Formulation and Evidence Contract}
\subsection{Managed Model Repair}
Radio-frequency (RF) sensing models couple human motion with propagation geometry,
users, and wireless hardware. A room change, receiver replacement, antenna movement,
or user shift can therefore make a maintained predictor inaccurate while the
underlying activity vocabulary remains unchanged. We consider a managed maintenance
event in which a bounded adaptation operator has already produced a candidate
predictor. RF-Repair acts between this operator and the model registry: it decides
how strongly the candidate should affect subsequent predictions. The decision is
made once per maintenance event and applied throughout subsequent sensing windows.

Let $f_0$ denote the maintained predictor and $f_1$ the adapted candidate. Both
produce class-probability vectors over the same declared output set
$\mathcal{K}$,
\begin{equation}
 \mathbf{p}_j(x)=p_j(y\mid x)\in[0,1]^{|\mathcal{K}|},\qquad j\in\{0,1\}.
\end{equation}
Candidate construction forms a modular upstream stage: $f_1$ may be
obtained by fine-tuning, domain adaptation, test-time adaptation, or another
bounded repair operator. This modularity makes deployment control independent of
the upstream adaptation algorithm and supports candidate-matched comparison of
installation policies.

\subsection{From Binary Replacement to Soft Installation}
A binary controller either retains $f_0$ or replaces it with $f_1$. RF-Repair
adds intermediate, evidence-qualified interventions through the probability-space mixture
\begin{equation}
 \mathbf{p}_{\lambda}(x)
 =(1-\lambda)\mathbf{p}_0(x)+\lambda\mathbf{p}_1(x),
 \qquad \lambda\in\Lambda,
 \label{eq:mixture}
\end{equation}
where the protocol-fixed action grid is
$\Lambda=\{0,0.25,0.5,0.75,1\}$. The deployed prediction is
$f_{\lambda}(x)=\arg\max_{k\in\mathcal{K}}p_{\lambda,k}(x)$.
Thus, $\lambda=0$ retains the maintained model, $\lambda=1$ fully installs the
candidate, and an intermediate value makes a bounded intervention while retaining
both predictors at serving time. Mixing class probabilities provides a common
interface across heterogeneous model families and preserves the endpoint predictions
of both checkpoints. The finite grid keeps every action directly auditable, bounds
evidence-evaluation cost, and avoids estimating a continuous mixture parameter from
limited labeled calibration data.
The expanded grid makes installation strength a decision variable.

\subsection{Evidence Roles and Evaluation Firewall}
A maintenance episode contains four statistically distinct roles. Adaptation
evidence $\mathcal{E}_a$ may be used to construct $f_1$. Labeled installation
evidence $\mathcal{I}$ estimates whether an action improves the shifted domain.
Retained-service evidence $\mathcal{R}$ checks compatibility with behavior the
service already supports. A held-out target partition $\mathcal{T}$ is used only
after the action has been fixed to evaluate deployment utility. In particular,
$\mathcal{T}$ is reserved exclusively for evaluating the action after $\lambda$,
the operating mode, the retained-service tolerance, and the action grid have been specified.

The controller bases its action solely on paired predictions of $f_0$ and $f_1$
over $\mathcal{I}$ and $\mathcal{R}$ and on protocol parameters fixed before target
evaluation. The same evidence-to-action mapping serves every dataset and keeps
the candidate fixed throughout the decision.
Dataset protocols may retain previously specified statistical parameters, such
as a retained-service tolerance, but the mapping from evidence to action is common to
all datasets. Identifiability of the declared metric is an evidence precondition.
An episode whose installation partition covers the declared activity support
proceeds to action evaluation. Otherwise, the controller selects $\lambda=0$ and
records the support status. This rule gives macro-F1 the same class semantics in
every episode.

Table~\ref{tab:notation} defines the notation used throughout the paper. Each
evidence partition has one role, and every reported target outcome is produced
after the controller has selected $\lambda$.

\begin{table}[!t]
\centering
\caption{Core notation and unique operational meaning.}
\label{tab:notation}
\scriptsize
\begin{tabular}{p{0.17\columnwidth} p{0.72\columnwidth}}
\toprule
Symbol & Meaning \\
\midrule
$f_0,f_1$ & Maintained predictor and fixed adapted candidate \\
$\lambda,\Lambda$ & Selected installation strength and fixed action grid \\
$\mathcal{E}_a$ & Adaptation evidence used to construct $f_1$ \\
$\mathcal{I}$ & Installation evidence used to qualify shifted-domain actions \\
$\mathcal{R}$ & Retained-service evidence used to constrain compatibility \\
$\mathcal{T}$ & Target partition used to evaluate the selected action \\
$\tau$ & Maximum protocol-specified lower-bound degradation on $\mathcal{R}$ \\
$\mathcal{V}$ & Eligible nonzero action set \\
\bottomrule
\end{tabular}
\end{table}

\section{RF-Repair Framework}
\label{sec:framework}
With the action grid and evidence roles defined, RF-Repair makes three control
decisions. First, \emph{eligibility} uses installation and retained-service
measurements to identify eligible nonzero actions. Second, \emph{evidence
strength} distinguishes a full candidate with a positive installation lower bound
from actions supported only by a positive point gain and determines the
intervention strength. Third, a protocol-fixed \emph{operating mode} decides
whether partial actions may cross the binary acceptance boundary. The first two
decisions use the available evidence. The mode expresses an application-level
deployment preference. The following rules implement these decisions in order.

\subsection{Action Eligibility and Evidence Strength}
Let $M(f,\mathcal{D})$ be the deployment metric on labeled evidence
$\mathcal{D}$. We use macro-F1 for HAR. For every $\lambda\in\Lambda$, define
the paired installation and retained-service gains relative to keeping $f_0$:
\begin{align}
 \Delta_{\mathcal{I}}(\lambda)
 &=M(f_{\lambda},\mathcal{I})-M(f_0,\mathcal{I}),\\
 \Delta_{\mathcal{R}}(\lambda)
 &=M(f_{\lambda},\mathcal{R})-M(f_0,\mathcal{R}).
 \label{eq:evidence_gains}
\end{align}
The two models are always evaluated on the same samples. We resample the paired
predictions within the protocol's specified strata or independent units. For
$\mathcal{D}\in\{\mathcal{I},\mathcal{R}\}$, the empirical lower bound is
\begin{equation}
 L_{\mathcal{D}}(\lambda)=Q_{\alpha}\!\left[
 M(f_{\lambda},\mathcal{D}^{*(b)})-
 M(f_0,\mathcal{D}^{*(b)})
 \right]_{b=1}^{B},
 \label{eq:paired_lower_bound}
\end{equation}
where $Q_{\alpha}$ is the lower empirical quantile and $B$ is the protocol-fixed
number of paired bootstrap draws. Pairing removes variation shared by the two
models, while stratification preserves the declared output support.
For a protocol with multiple retained-service metrics $q\in\mathcal{Q}_{\mathcal R}$,
we apply Eq.~\eqref{eq:paired_lower_bound} to each metric $M_q$ and define
$L_{\mathcal R}(\lambda)=\min_{q\in\mathcal{Q}_{\mathcal R}}
L_{\mathcal R,q}(\lambda)$. Thus, the retained-service condition below requires
every specified metric to pass the same tolerance. A single-metric protocol has
$\mathcal{Q}_{\mathcal R}$ containing only its deployment metric. CSI-Bench uses
macro-F1 and fall recall, with the protocol lower-tail probability divided
equally between their two bounds.

Given a protocol-specified retained-service tolerance $\tau\geq0$, the eligible nonzero
action set is
\begin{equation}
 \mathcal{V}=\left\{\lambda\in\Lambda\setminus\{0\}:\
 \Delta_{\mathcal{I}}(\lambda)>0\ \land\
 L_{\mathcal{R}}(\lambda)\geq-\tau\right\}.
 \label{eq:eligible_actions}
\end{equation}
The strict point-gain condition allocates deployment coverage to actions that
improve the observed installation evidence. The retained lower bound is a
service-compatibility constraint: $\tau$ is the largest accepted lower-confidence
degradation relative to $f_0$ on $\mathcal{R}$. A positive $\tau$ accommodates
small metric variation while keeping the service constraint explicit.
Eligibility means that an action passes both empirical installation and
retained-service conditions. Bootstrap bounds summarize the local evidence for each
action, while the target partition remains reserved for evaluating the selected
deployment. 
Section~VI-C compares this per-action construction with a stricter joint-qualification gate over the complete action family.
These per-action bootstrap bounds summarize local paired sampling variation.
Because multiple actions are evaluated and selected on the same installation
partition, they do not provide simultaneous or post-selection error control over
$\Lambda$. The tail probability $\alpha$ is also not a bound on future target harm.

The controller distinguishes full installation with a positive lower bound from a
positive but uncertain one through
\begin{equation}
 S=\mathbb{I}\!\left[1\in\mathcal{V}\ \land\
 L_{\mathcal{I}}(1)>0\right].
 \label{eq:strong_full}
\end{equation}
When $S=1$, the entire candidate has a positive lower installation bound and
satisfies the retained-service constraint. RF-Repair then uses the complete candidate
to realize the supported gain. Otherwise, the smallest eligible action is the
minimum departure from the maintained predictor that still satisfies the observed
improvement and compatibility conditions. This ordered response converts evidence
resolution into an interpretable intervention-strength rule.

\begin{figure*}[!t]
\centering
\resizebox{0.96\textwidth}{!}{%
\begin{tikzpicture}[
    font=\footnotesize,
    >=Latex,
    block/.style={draw=rfblue, align=center, minimum width=2.5cm, minimum height=0.88cm, rounded corners=2pt, fill=rflightblue},
    evidence/.style={draw=rfgreen, align=center, minimum width=3.25cm, minimum height=0.88cm, rounded corners=2pt, fill=rflightgreen},
    decision/.style={draw=rforange, diamond, aspect=2.0, align=center, inner sep=1pt, fill=rflightorange},
    arrow/.style={->, thick}
]
\node[block] (event) {Managed deployment\\change};
\node[block, right=0.65cm of event] (models) {Maintained $f_0$ and\\bounded candidate $f_1$};
\node[evidence, right=0.65cm of models] (grid) {Evaluate $\lambda\in\Lambda$ on \\$\mathcal{I}$ and $\mathcal{R}$, $\Delta_{\mathcal I},L_{\mathcal I},L_{\mathcal R}$};
\node[block, right=0.65cm of grid] (eligible) {Construct eligible\\action set $\mathcal{V}$};
\node[decision, right=0.75cm of eligible] (mode) {Frozen\\mode};
\node[block, above right=0.65cm and 0.75cm of mode] (conservative) {Conservative\\$\lambda_{\mathrm C}$};
\node[block, below right=0.65cm and 0.75cm of mode] (expansion) {Expansion\\$\lambda_{\mathrm E}$};
\node[block, right=3.65cm of mode] (deploy) {Deploy $f_{\lambda}$\\and log evidence};
\node[block, below=1.05cm of deploy] (target) {Held-out target $\mathcal{T}$\\evaluation only};

\draw[arrow] (event) -- (models);
\draw[arrow] (models) -- (grid);
\draw[arrow] (grid) -- (eligible);
\draw[arrow] (eligible) -- (mode);
\draw[arrow] (mode) -- (conservative);
\draw[arrow] (mode) -- (expansion);
\coordinate (merge) at ($(deploy.west)+(-0.55cm,0)$);
\draw[thick] (conservative.east) -| (merge);
\draw[thick] (expansion.east) -| (merge);
\draw[arrow] (merge) -- (deploy.west);
\draw[arrow, dashed] (deploy.south) -- (target.north);
\end{tikzpicture}}
\caption{RF-Repair evidence-qualified soft installation. Green blocks construct
the eligible action set, and the orange decision applies a protocol-fixed
operating preference. The short dashed arrow leads to held-out target
evaluation only after the deployment action has been selected.}
\label{fig:framework}
\end{figure*}
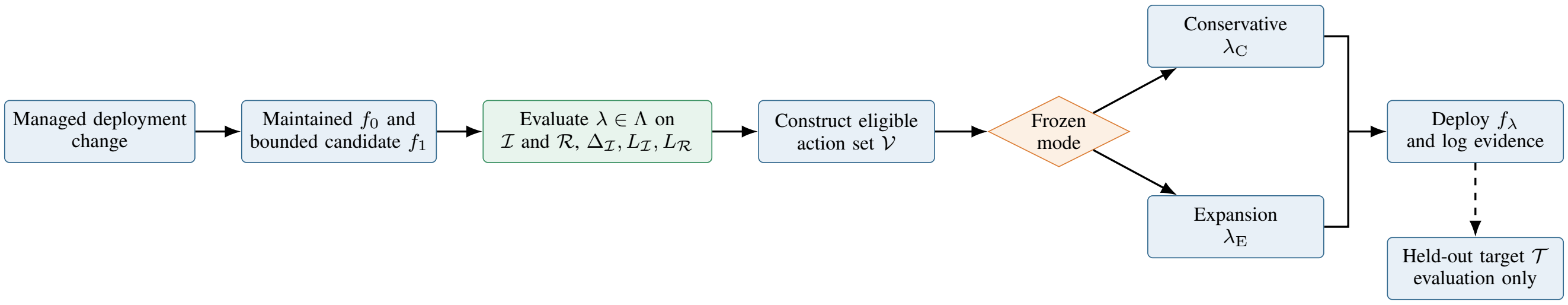
\subsection{Protocol-Fixed Operating Modes}
The operating mode encodes an application-level preference between intervention
coverage and preservation of the binary acceptance boundary. Both modes consume
the same evidence state. A deployment selects the mode as part of its maintenance
policy and then applies it consistently to future events.

\noindent\textit{Conservative mode.}
Conservative mode permits a nonzero action only if the full candidate would pass
the binary eligibility gate:
\begin{equation}
 \lambda_{\mathrm{C}}=
 \begin{cases}
 0, & 1\notin\mathcal{V},\\
 1, & S=1,\\
 \min\mathcal{V}, & \text{otherwise}.
 \end{cases}
 \label{eq:conservative_mode}
\end{equation}
It softens candidates inside the binary acceptance boundary and preserves binary
rejections. This mode serves applications that value the established replacement
boundary while seeking a gentler response when the full candidate lacks a positive
lower installation bound.

\noindent\textit{Expansion mode.}
Expansion mode allows an eligible partial action even when the full candidate
fails:
\begin{equation}
 \lambda_{\mathrm{E}}=
 \begin{cases}
 1, & S=1,\\
 \min\mathcal{V}, & S=0\ \land\ \mathcal{V}\neq\emptyset,\\
 0, & \mathcal{V}=\emptyset.
 \end{cases}
 \label{eq:expansion_mode}
\end{equation}
This mode assigns eligible partial interventions to episodes whose complete candidate
violates eligibility. It serves applications that place greater value on responding
to a detected shift and exposes utility, coverage, and harmful change as a joint
operating point.

\textit{Binary installation as a special case.}
Restricting the action grid to $\Lambda_{\mathrm{B}}=\{0,1\}$ yields
\begin{equation}
 \lambda_{\mathrm{B}}=\mathbb{I}[1\in\mathcal{V}].
 \label{eq:binary_endpoint}
\end{equation}
For this two-action grid, $\min\mathcal{V}=1$ whenever the set is nonempty, so
both operating modes reduce exactly to Eq.~\eqref{eq:binary_endpoint}, regardless
of $S$. Binary installation is therefore an exact special case of the
soft-installation framework. This relation provides a candidate-matched
action-grid ablation: every
comparison uses the same $f_0$, $f_1$, and evidence partitions, and changes only
the set of deployable interventions.

\subsection{End-to-End Controller}
Fig.~\ref{fig:framework} summarizes the controller. The candidate builder is
executed once. RF-Repair then evaluates every protocol-fixed action on installation and retained
evidence, constructs $\mathcal{V}$, applies one protocol-fixed mode, and records the
complete decision table. The candidate remains fixed, and target outcomes enter
the workflow after action selection as evaluation evidence.

\begin{algorithm}[!t]
\small
\caption{RF-Repair Soft Installation}\label{alg:rfrepair}
\begin{algorithmic}[1]
\STATE \textbf{Input:} $f_0,f_1,\mathcal{I},\mathcal{R},\Lambda,\alpha,B,\tau$ and protocol-fixed mode $m$
\FOR{$\lambda\in\Lambda$}
    \STATE Form $f_{\lambda}$ by Eq.~\eqref{eq:mixture}
    \STATE Compute $\Delta_{\mathcal I}(\lambda)$, $L_{\mathcal I}(\lambda)$, and $L_{\mathcal R}(\lambda)$
\ENDFOR
\STATE Construct $\mathcal{V}$ by Eq.~\eqref{eq:eligible_actions} and $S$ by Eq.~\eqref{eq:strong_full}
\IF{$m=\mathrm{Conservative}$}
    \STATE $\lambda^*\leftarrow\lambda_{\mathrm C}$ by Eq.~\eqref{eq:conservative_mode}
\ELSE
    \STATE $\lambda^*\leftarrow\lambda_{\mathrm E}$ by Eq.~\eqref{eq:expansion_mode}
\ENDIF
\STATE Record all per-action evidence, $m$, and $\lambda^*$
\STATE \textbf{Output:} deployed predictor $f_{\lambda^*}$ and audit record
\end{algorithmic}
\end{algorithm}

\subsection{Auditability and Computational Cost}
Each episode records the full per-weight evidence table, selected mode, selected
weight, protocol tolerance, and endpoint-reproduction audit. This record makes it
possible to distinguish a failure of candidate quality from a failure of the
installation controller. Because an intermediate action evaluates both predictors,
soft installation retains two checkpoints and performs approximately two forward passes.
Evidence evaluation also scales with $|\Lambda|$ because paired bounds are computed
for every action. The reported operating point therefore includes utility,
coverage, harmful change, and computational cost.

\section{Instantiation for WiFi CSI HAR}
\label{sec:har_instantiation}
\subsection{Probability and Metric Adapter}
For WiFi CSI HAR, $\mathcal{K}$ is the declared activity vocabulary and $M$ is
macro-F1. Model-specific probability outputs are aligned to the same activity
order before Eq.~\eqref{eq:mixture} is applied. Missing model classes receive
zero probability, and the $\lambda=1$ argmax must reproduce the original candidate
prediction exactly. The endpoint audit records probability-adapter validity for
every episode.

Installation evidence is class-stratified target-domain data held out from
candidate fitting. Retained-service evidence represents previously supported users,
environments, or receiver conditions. Within an episode, the eligibility bounds
resample paired predictions using the protocol-specified activity or sample strata.
Population-level comparisons separately use the specified participant,
environment, or receiver unit. Deterministic repeats are averaged within their
independent units. The target test labels compute the
counterfactual outcome of the already selected action.

\subsection{Candidate and Shift Interfaces}
The evaluated episodes cover environment, participant, and receiver/link shifts.
RF-Repair uses one common branch for these shift types. Each adapter exposes
the same objects: aligned base and candidate probabilities, installation labels,
retained-service labels, a protocol tolerance, and an independent-unit identifier.
Candidate generation remains whatever bounded operator was frozen for the dataset,
so comparisons among binary installation and the two operating modes are checkpoint matched.

The fixed action grid, retained-service tolerance, bootstrap tail probability, and
operating mode together define a deployment protocol. Holding this protocol across
episodes makes utility, coverage, harmful change, and cost directly comparable and
keeps each selected action reproducible from its recorded evidence.

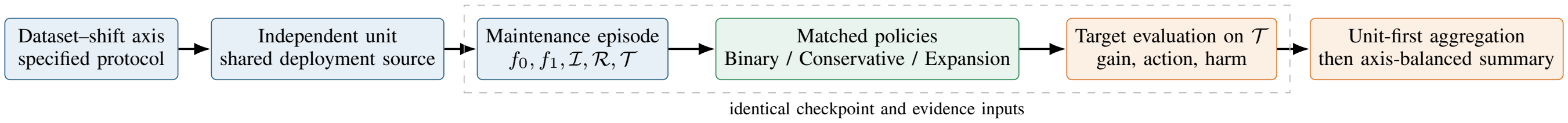
\begin{figure*}[!t]
\centering
\resizebox{0.98\textwidth}{!}{%
\begin{tikzpicture}[
    font=\footnotesize,
    >=Latex,
    node distance=0.45cm,
    data/.style={draw=rfblue, fill=rflightblue, rounded corners=2pt, align=center, minimum height=0.85cm, minimum width=2.4cm},
    control/.style={draw=rfgreen, fill=rflightgreen, rounded corners=2pt, align=center, minimum height=0.85cm, minimum width=2.6cm},
    result/.style={draw=rforange, fill=rflightorange, rounded corners=2pt, align=center, minimum height=0.85cm, minimum width=2.6cm},
    arrow/.style={->, thick}
]
\node[data] (axis) {Dataset--shift axis\\specified protocol};
\node[data, right=of axis] (unit) {Independent unit\\shared deployment source};
\node[data, right=of unit] (episode) {Maintenance episode\\$f_0,f_1,\mathcal I,\mathcal R,\mathcal T$};
\node[control, right=0.65cm of episode] (policies) {Matched policies\\Binary / Conservative / Expansion};
\node[result, right=0.65cm of policies] (target) {Target evaluation on $\mathcal T$\\gain, action, harm};
\node[result, right=of target] (aggregate) {Unit-first aggregation\\then axis-balanced summary};
\draw[arrow] (axis) -- (unit);
\draw[arrow] (unit) -- (episode);
\draw[arrow] (episode) -- (policies);
\draw[arrow] (policies) -- (target);
\draw[arrow] (target) -- (aggregate);
\node[draw=gray!55, dashed, fit=(episode)(policies)(target), inner sep=5pt, label={[font=\scriptsize]below:identical checkpoint and evidence inputs}] {};
\end{tikzpicture}}
\caption{Evaluation protocol and aggregation hierarchy. The hierarchy mirrors the
controller's episode-level inputs, groups repeated observations by their independent
deployment source, and gives each dataset--shift axis equal weight. Green applies the
candidate-matched deployment policies, and orange blocks compute outcomes after
action selection.}
\label{fig:evalprotocol}
\end{figure*}
\section{Experimental Evaluation}
\subsection{Evaluation Protocol and Statistical Units}
The evaluation mirrors the controller interface. RF-Repair receives one maintained
model $f_0$, one adapted candidate $f_1$, installation evidence $\mathcal I$, and
retained-service evidence $\mathcal R$, then selects one action for a maintenance
episode. The held-out target partition $\mathcal T$ is used only after that selection
to measure the outcome. Every compared policy receives the same $f_0$, $f_1$,
$\mathcal I$, $\mathcal R$, and $\mathcal T$, so policy differences arise from the
installation rule rather than from candidate construction or evidence allocation.

The public datasets contain repeated episodes from the same deployment source and
have unequal numbers of episodes. Treating all episodes as independent would count
repeated conditions multiple times and allow larger datasets to dominate the
cross-dataset result. We therefore organize the evaluation into three levels. A
\emph{maintenance episode} is the atomic controller comparison described above.
Episodes sharing a participant, environment, subject, or receiver/link configuration
form an \emph{independent unit}; deterministic repeats are averaged at this level.
A dataset--shift pairing forms an \emph{axis} because it uses one shift mechanism,
episode-construction protocol, and independent-unit definition. Unit-level results
are aggregated within each axis, and the primary summary gives all six axes equal
weight. This hierarchy produces 224 episodes in 46 independent units. The three
physical CSI events come from one acquisition campaign and are therefore reported
separately as a trajectory-level case study rather than included in the six-axis
population summary.

The results follow this comparison and aggregation path. We first report the
utility, coverage, and harmful-unit operating points of the three policies,
then examine how they vary across shift axes. Matched ablations and competing
action rules identify the effects of action selection. Retained-service
tolerance sensitivity, serving cost, and the physical CSI case study complete
the evaluation. Fig.~\ref{fig:evalprotocol} summarizes the protocol.

\subsection{Datasets, Candidate Models, and Parameters}
Table~\ref{tab:datasets} summarizes the evaluation axes. The 4TU activity dataset
provides participant--day shifts \cite{kleinbrinke2019csi}. CSI-Bench contributes
fall-detection user shifts \cite{zhu2025csibench}. MM-Fi contributes environment
shifts \cite{yang2023mmfi}. OPERAnet contributes receiver/link shifts
\cite{bocus2022operanet}. Widar3.0 contributes environment and subject shifts
through its body-coordinate velocity profile (BVP) representation
\cite{zheng2019widar3}. Each axis retains its
natural deployment unit, and repeated splits are averaged within that unit for
population-level summaries.

\begin{table*}[!t]
\centering
\caption{Evaluation axes and statistical units.}
\label{tab:datasets}
\scriptsize
\begin{tabular}{l l l r r l}
\toprule
Dataset & Shift axis & Backbone & Episodes & Units & $\tau$ \\
\midrule
4TU CSI & Participant--day & Tree ensemble & 60 & 6 & 0.05 \\
CSI-Bench FallDetection & User & Tree ensemble & 90 & 9 & 0.05 \\
MM-Fi WiFi CSI & Environment & Tree ensemble & 40 & 4 & 0.05 \\
OPERAnet & Receiver/link & Tree ensemble & 14 & 7 & 0.05 \\
Widar3.0 & Environment & CNN--GRU & 12 & 12 & 0.01 \\
Widar3.0 & Subject & CNN--GRU & 8 & 8 & 0.01 \\
\midrule
Physical CSI & Receiver geometry & Tree ensemble & 3 & 1 campaign & 0.05 \\
\bottomrule
\end{tabular}
\end{table*}

Compact CSI adapters use probability-capable tree ensembles, while Widar3.0 uses
a convolutional neural network--gated recurrent unit (CNN--GRU) over normalized
$20\times20\times20$ BVP tensors. Each axis fixes its source/target construction,
adaptation operator, evidence partitions, activity vocabulary, and random seeds
for all matched controller comparisons. The controller
then consumes aligned base and candidate probabilities through the common interface
in Sec.~\ref{sec:har_instantiation}. At $\lambda=1$, every adapter reproduces the original candidate metric
to numerical tolerance $10^{-12}$.

The retained-service tolerance $\tau$ has the operational meaning defined in
Table~\ref{tab:notation}. It is a service budget rather than a parameter estimated
from target utility: 0.05 permits at most a five-point lower-bound loss in retained
macro-F1 for compact CSI and the physical protocol, while the earlier Widar
protocol uses the stricter value 0.01. The one-sided tail probability
$\alpha=0.10$ balances evidence resolution and intervention coverage in these
small installation sets. The quarter-step action grid bounds evaluation cost and
avoids continuous tuning on the installation partition. These protocol choices
remain fixed across the three policies within every axis. Section~\ref{sec:component} reports common
$\tau$, $\alpha$, and grid alternatives.

The study uses a protocol-fixed retrospective replay. The final cross-dataset
framework was frozen after the public-data outcomes had become
available. This chronology motivates candidate-matched mechanism and operating-point
inference. Code,
axis manifests, random seeds, per-episode action tables, and exact execution
commands are released at
\url{https://github.com/gyy0926/RF-Repair}. The release records source and
target domain keys, activity vocabularies and exclusions, adaptation operators,
membership of $\mathcal{I}$, $\mathcal{R}$, and $\mathcal{T}$, and the resampling
unit for every axis. 

\subsection{Deployment Policies and Matched Ablations}
The primary comparison contains three deployment policies applied to identical
episodes:
\begin{itemize}
    \item \textbf{Binary}: the $\{0,1\}$ special case in
    Eq.~\eqref{eq:binary_endpoint}.
    \item \textbf{Conservative}: the mode that adjusts strength inside the Binary
    acceptance boundary in Eq.~\eqref{eq:conservative_mode}.
    \item \textbf{Expansion}: the mode that admits partial eligible actions across the full
    space in Eq.~\eqref{eq:expansion_mode}.
\end{itemize}
The maintained model ($\lambda=0$) defines the zero-gain reference. Additional
matched ablations evaluate unconditional full installation, fixed weights
$\lambda\in\{0.25,0.5,0.75,1\}$, a coarse $\{0,0.5,1\}$ grid, the minimum eligible
action, the eligible action with maximum installation gain, confidence adaptation
with the retention constraint removed, and a target-oracle eligible weight. A
Bonferroni-style joint gate separately tests stricter action qualification by
requiring a positive installation bound and a tolerated retained-service lower
bound. The
target oracle identifies the best eligible weight using the held-out target outcome.
It is an analytical upper bound. Its gap quantifies the remaining opportunity in
evidence-to-action selection.

\subsection{Metrics and Statistical Analysis}
For episode $e$, deployed utility is
$u_e=M(f_{\lambda_e},\mathcal{T}_e)-M(f_0,\mathcal{T}_e)$. Selecting
$\lambda_e=0$ gives $u_e=0$. Axis utility $U_a$ and coverage $C_a$ are the mean
of $u_e$ and $\mathbb{I}[\lambda_e>0]$ within axis $a$. An installation is harmful
when its target macro-F1 gain is negative. CSI-Bench uses its protocol-specified composite
event: negative macro-F1 gain or negative fall-recall gain. For each independent
unit, $h=1$ when any episode in that unit contains a harmful installation. Axis harm
rate $H_a$ is the mean of this indicator over units.

The primary cross-axis statistics are
\begin{equation}
 (\bar U,\bar C,\bar H)=\frac{1}{6}\sum_{a=1}^{6}(U_a,C_a,H_a),
 \label{eq:axis_balanced_summary}
\end{equation}
which gives every specified shift axis equal influence. We report the total
number of harmful units with its $46$-unit denominator alongside $\bar H$. These
quantities use different weighting and therefore answer complementary questions.
We call $\bar C$ \emph{axis-balanced coverage}. Episode-weighted coverage is
$C_{\mathrm{ep}}=\sum_e\mathbb{I}[\lambda_e>0]/224$. The former gives every shift
axis equal influence. The latter is the literal fraction of the 224 episodes that
receive a nonzero action.
Installed-conditional gain averages $u_e$ over episodes with $\lambda_e>0$, and a
positive-gain axis satisfies $U_a>0$. Brier score is the mean squared difference
between the predicted probability vector and the one-hot label. Ten-bin expected
calibration error (ECE) is the sample-weighted absolute gap between accuracy and
mean confidence across confidence bins. We additionally report selected-weight
distributions, evidence-evaluation time, serving latency, and serialized model size.

A deployment operating point is the vector $(\bar U,\bar C,\bar H,$ latency,
size$)$. Policy A dominates policy B when A is at least as good on utility and
coverage, no worse on harm and cost, and strictly better on at least one dimension.
Policies that are not dominated under this rule are reported as distinct operating points.

Deterministic repeats are first averaged within their specified independent
units. Axis-level contrasts use 20,000 paired cluster-bootstrap draws over those
units while preserving policy pairing. For cross-axis policy contrasts, the six
axes remain fixed, units are resampled independently within each axis, and the six
draw-specific axis estimates are averaged. We report two-sided 95\% percentile
intervals for gain, axis-balanced coverage, and harmful-unit rate differences.
Leave-one-axis-out analysis measures the influence of each axis. Practical-margin sensitivity uses utility margins
$\{0.005,0.01,0.02\}$ and harm-rate margins $\{0,0.025,0.05\}$.

Within an episode, the retained lower bound uses the protocol's fixed bootstrap
budget: 500 draws for Widar3.0 and OPERAnet, 2,000 for 4TU, CSI-Bench, and MM-Fi,
and 20,000 for the physical campaign. The protocol lower-tail probability is
$0.10$, divided equally between the two CSI-Bench retention metrics to preserve
the protocol familywise tail probability.
Sensitivity analysis evaluates common tail probabilities
$\{0.01,0.025,0.05,0.10,0.20\}$ and retained-service tolerances
$\{0,0.001,0.0025,0.005,0.01,0.02,0.035,0.05,0.10\}$. Brier score and ECE characterize the probability mixtures
after action selection.

\section{Experimental Results}
\subsection{Primary Utility--Coverage--Harm Operating Points}
Table~\ref{tab:primary} reports the axis-balanced operating points. Binary
installation obtains the largest mean deployed gain, $+0.082$, at 0.581
axis-balanced coverage and 10 harmful units. Its episode-weighted coverage is
119/224, or 0.531. Conservative preserves both coverage measures, records eight
harmful units, and obtains $+0.076$ gain by softening accepted candidates.
Expansion raises axis-balanced coverage to 0.714 and episode-weighted coverage to
139/224, or 0.621. Its axis-level gain point estimates are positive on all six
axes and it records 11 harmful units. Under the point-estimate dominance rule,
each policy is descriptively nondominated: Binary leads utility and cost,
Conservative has the lowest observed harmful-unit rate, and Expansion leads coverage.

\begin{table*}[!t]
\centering
\caption{Primary operating points. Gain, axis coverage, and harm rate use
axis-balanced weighting. Episode coverage pools the 224 episodes. Harmful units
are counts over the 46 independent units.}
\label{tab:primary}
\scriptsize
\begin{tabular}{l r r r r r r r r}
\toprule
Policy & Mean gain & Axis cov. & Episode cov. & Harmful units & Mean harm & Axes $U_a>0$ & Latency & Size \\
\midrule
Binary & +0.082 & 0.581 & 0.531 & 10/46 & 0.283 & 4/6 & 1.00$\times$ & 1.00$\times$ \\
Conservative & +0.076 & 0.581 & 0.531 & 8/46 & 0.246 & 4/6 & 2.02$\times$ & 1.99$\times$ \\
Expansion & +0.078 & 0.714 & 0.621 & 11/46 & 0.297 & 6/6 & 2.02$\times$ & 1.99$\times$ \\
\bottomrule
\end{tabular}
\end{table*}

\begin{table}[!t]
\centering
\caption{Axis-balanced paired differences from Binary with 95\% fixed-axis
cluster-bootstrap intervals.}
\label{tab:primary_intervals}
\scriptsize
\setlength{\tabcolsep}{3pt}
\begin{tabular}{l r r}
\toprule
Difference & Conservative & Expansion \\
\midrule
Gain & $-0.006$ $[-0.013,-0.001]$ & $-0.004$ $[-0.011,+0.002]$ \\
Coverage & $0.000$ $[0.000,0.000]$ & $+0.133$ $[+0.067,+0.206]$ \\
Harmful-unit rate & $-0.037$ $[-0.093,0.000]$ & $+0.014$ $[-0.042,+0.074]$ \\
\bottomrule
\end{tabular}
\end{table}

\begin{figure}[!t]
\centering
\begin{tikzpicture}[x=1cm,y=1cm,font=\scriptsize]
\draw[->,thick] (0,0) -- (5.45,0) node[right,align=left] {Axis-balanced\\coverage};
\draw[->,thick] (0,0) -- (0,3.75) node[above,align=center] {Axis-balanced\\gain};
\foreach \x/\lab in {0/.55,1.25/.60,2.5/.65,3.75/.70,5/.75}{
  \draw (\x,0.06)--(\x,-0.06) node[below] {\lab};
}
\foreach \y/\lab in {0/.072,1.17/.076,2.33/.080,3.5/.084}{
  \draw (0.06,\y)--(-0.06,\y) node[left] {\lab};
  \draw[gray!20] (0,\y)--(5,\y);
}
\draw[densely dashed,gray!55] (0.78,1.07)--(0.78,2.91);
\filldraw[fill=rfblue,draw=rfblue!70!black] (0.78,2.91) circle (2.5pt)
  node[above right,align=left] {Binary\\$H=10/46$};
\filldraw[fill=rfgreen,draw=rfgreen!70!black] (0.78,1.07) circle (2.5pt)
  node[below right,align=left] {Conservative\\$H=8/46$};
\filldraw[fill=rforange,draw=rforange!70!black] (4.10,1.75) circle (2.5pt)
  node[above left,align=right] {Expansion\\$H=11/46$};
\end{tikzpicture}
\caption{Utility--coverage operating points. Labels report harmful independent
units. The three policies remain distinct when serving cost and harm are included.}
\label{fig:operatingpoints}
\end{figure}
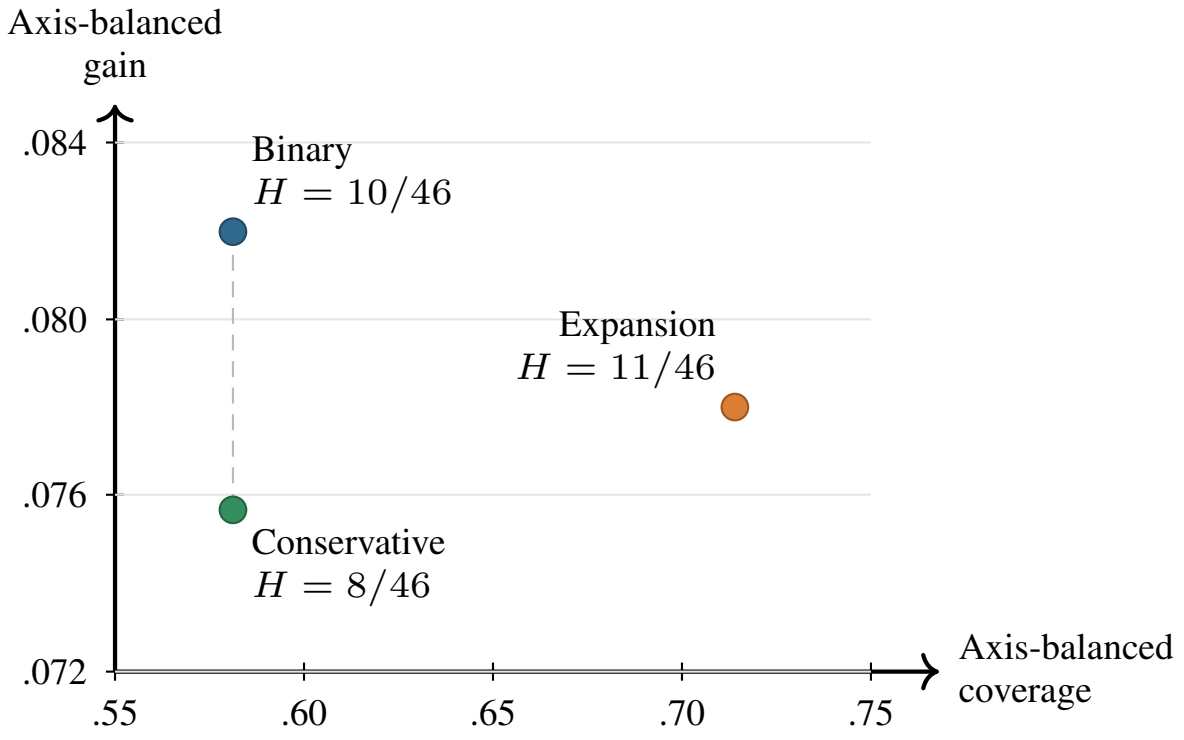

Table~\ref{tab:primary_intervals} quantifies uncertainty in the movement between
operating points. Conservative's harmful-unit-rate interval reaches zero difference,
while its utility interval remains below zero. Expansion's coverage interval excludes
zero. Its utility and harmful-unit-rate intervals include zero. Practical-margin sensitivity places the
point estimate for Conservative within a 0.01 utility margin and Expansion within
a 0.005 margin. Both point estimates fit within a 0.05 harm-rate margin.

\subsection{Cross-Axis Heterogeneity}
Table~\ref{tab:axisresults} shows that the aggregate trade-off arises through
different shift-specific mechanisms. On 4TU, all policies reach full coverage and
large positive gain. Soft strength changes the selected weight more than the
decision boundary. On CSI-Bench, Conservative records three harmful users rather
than five, while Expansion changes the mean-gain point estimate from negative to near zero.
MM-Fi remains the most difficult axis: every environment contains a harmful
episode, although Expansion moves the mean deployed-gain point estimate slightly above zero.
OPERAnet benefits from one additional partial action. On Widar3.0, Expansion
raises environment coverage from 0.583 to 0.833 and subject coverage from 0.750
to 1.000, while Binary retains the largest mean utility.

\begin{table*}[!t]
\centering
\caption{Axis-level results. Each cell reports deployed gain / episode coverage /
harmful independent units.}
\label{tab:axisresults}
\scriptsize
\begin{tabular}{l c c c}
\toprule
Axis & Binary & Conservative & Expansion \\
& Gain / coverage / harm & Gain / coverage / harm & Gain / coverage / harm \\
\midrule
4TU participant--day & +0.3474 / 1.000 / 0/6 & +0.3420 / 1.000 / 0/6 & +0.3420 / 1.000 / 0/6 \\
CSI-Bench user & -0.0045 / 0.256 / 5/9 & -0.0009 / 0.256 / 3/9 & +0.0003 / 0.356 / 5/9 \\
MM-Fi environment & -0.0007 / 0.400 / 4/4 & -0.0003 / 0.400 / 4/4 & +0.0001 / 0.525 / 4/4 \\
OPERAnet receiver & +0.0186 / 0.500 / 1/7 & +0.0186 / 0.500 / 1/7 & +0.0194 / 0.571 / 1/7 \\
Widar environment & +0.0520 / 0.583 / 0/12 & +0.0350 / 0.583 / 0/12 & +0.0440 / 0.833 / 1/12 \\
Widar subject & +0.0791 / 0.750 / 0/8 & +0.0597 / 0.750 / 0/8 & +0.0622 / 1.000 / 0/8 \\
\bottomrule
\end{tabular}
\end{table*}

Expansion adds 20 episodes beyond the binary boundary: nine on CSI-Bench, five on
MM-Fi, one on OPERAnet, three on Widar environments, and two on Widar subjects.
Their respective mean target gains are +0.0123, +0.0036, +0.0116,
+0.0362, and +0.0099. Five of these 20 added episodes are harmful. This
decomposition shows that expanded coverage has positive average value on every
axis where it is exercised and also carries episode-level variation.

\subsection{Component and Competing-Controller Analysis}
\label{sec:component}
Fixed-weight results establish that one global mixture is insufficient across
heterogeneous shifts. Full installation is strongest on 4TU and Widar, whereas
$\lambda=0.25$ is the strongest fixed action on CSI-Bench and different
intermediate values lead on MM-Fi and OPERAnet. The constrained target oracle
obtains positive mean gain on every axis, ranging from +0.0046 on MM-Fi to
+0.3480 on 4TU. The gap between this upper bound and the selected action
quantifies remaining evidence-to-action selection opportunity.

Table~\ref{tab:design_ablation} compares alternative ways to use the same action
grid and evidence. Always taking the smallest eligible action preserves Expansion
coverage but over-shrinks strong 4TU and Widar candidates. Selecting the eligible
action with maximum installation-set gain recovers aggregate utility but records
12 harmful units. The two modes occupy different positions relative to Binary:
Conservative retains its coverage and records a lower harmful-unit point estimate
at a utility and serving-cost penalty. Expansion increases axis-balanced coverage
from 0.581 to 0.714 and obtains +0.078 mean gain versus Binary's +0.082,
also at higher serving cost.

\begin{table*}[!t]
\centering
\caption{Matched design alternatives using identical candidates and evidence.
Coverage is reported with axis-balanced and episode-weighted aggregation.}
\label{tab:design_ablation}
\scriptsize
\begin{tabular}{l l r r r r}
\toprule
Policy & Action rule & Gain & Axis cov. & Episode cov. & Harmful units \\
\midrule
Binary & Eligible full action only & +0.082 & 0.581 & 0.531 & 10/46 \\
Smallest eligible & Minimum nonzero $\lambda$ & +0.031 & 0.714 & 0.621 & 12/46 \\
Installation argmax & Maximize gain on $\mathcal I$ & +0.079 & 0.714 & 0.621 & 12/46 \\
Conservative & Evidence strength inside Binary boundary & +0.076 & 0.581 & 0.531 & 8/46 \\
Expansion & Evidence strength over all eligible actions & +0.078 & 0.714 & 0.621 & 11/46 \\
\bottomrule
\end{tabular}
\end{table*}

Table~\ref{tab:joint_gate} reports the stricter joint-qualification replay. Stored
lower bounds at common alpha values are available for five axes. For per-bound tail probability
$a$, the jointly qualified set is
\begin{equation}
 \mathcal V_{\mathrm J}(a)=\{\lambda\in\Lambda\setminus\{0\}:\
 L_{\mathcal I,a}(\lambda)>0\ \land\
 L_{\mathcal R,a}(\lambda)\geq-\tau\}.
 \label{eq:joint_gate_set}
\end{equation}
The gate returns zero when this set is empty. Otherwise, it lexicographically
maximizes $\bigl(L_{\mathcal I,a}(\lambda),\Delta_{\mathcal I}(\lambda),-\lambda\bigr)$
over $\mathcal V_{\mathrm J}(a)$. The strict replay uses $a=0.01$ for each of the
four nonzero actions and its two bounds. This is a nominal Bonferroni-style
allocation of at most $8a=0.08$ across the eight action-bound pairs. Joint qualification
reduces the harmful-unit count from six to five, while axis-balanced coverage falls
from 0.786 to 0.508. Relaxing the per-bound alpha to 0.20 recovers part of the
coverage and is reported only as sensitivity, without a family-error interpretation.
These results show that
family-level qualification primarily changes admission coverage and offers a
lower-harm, lower-coverage alternative to the registered operating modes.

\begin{table}[!t]
\centering
\caption{Joint-qualification replay on the five axes with stored alpha-indexed
bounds. Gain and coverage use axis-balanced weighting.}
\label{tab:joint_gate}
\scriptsize
\setlength{\tabcolsep}{3pt}
\begin{tabular}{l r r r r}
\toprule
Selector & Gain & Axis cov. & Episode cov. & Harmful units \\
\midrule
Expansion & +0.0936 & 0.786 & 0.799 & 6/37 \\
Joint gate, $\alpha=.01$ & +0.0804 & 0.508 & 0.627 & 5/37 \\
Joint gate, $\alpha=.20$ & +0.0904 & 0.649 & 0.709 & 5/37 \\
\bottomrule
\end{tabular}
\end{table}

The confidence branch separates full candidates with a positive installation lower bound from
weaker evidence. Episodes with $S=1$, meaning the full action has a positive
installation lower bound and satisfies retention eligibility, show large gains on
4TU, OPERAnet, and both Widar axes. The corresponding MM-Fi episodes average
$-0.0041$, consistent with weak
installation-to-target association on that dataset. Spearman associations between
installation and target gain are high on 4TU (0.781--0.837 across nonzero weights)
and lower on CSI-Bench, MM-Fi, and OPERAnet. At the configured tolerances, the
retention condition leaves the always-minimum action set unchanged. This stability
shows that the service budget does not veto actions in the low-conflict episodes.
The tolerance sensitivity in Sec.~\ref{sec:tau_sensitivity} shows where the
same constraint becomes active. Across common bootstrap tail probabilities, increasing
$\alpha$ raises coverage and mean gain and eventually raises harmful units. For
Expansion, harmful units across the five axes with probability records are five for
$\alpha\leq0.05$, six at 0.10, and seven at 0.20. Leave-one-axis-out utility
differences retain the same direction for every omitted axis. Removing the dominant
4TU axis leaves five-axis mean gain point estimates of +0.0289, +0.0224, and
+0.0252 for Binary, Conservative, and Expansion, respectively. The median-axis
gains are +0.0353, +0.0268, and +0.0317. These reduced five-axis estimates
remain positive, although this sensitivity calculation does not add new uncertainty
intervals.

Probability diagnostics on the same five axes show average Brier-score
changes of $-0.0776$ for Conservative and $-0.0803$ for Expansion at the
protocol tail probabilities. ECE changes are +0.0035 and +0.0024,
respectively. The mixtures therefore improve squared probabilistic accuracy while
slightly increasing confidence-bin mismatch.

\subsection{Retained-Service Tolerance Sensitivity}
\label{sec:tau_sensitivity}
The retained-service tolerance changes which actions satisfy
$L_{\mathcal R}(\lambda)\geq-\tau$. To isolate its effect, we replay Binary,
Conservative, and Expansion on identical candidate and evidence ledgers at each
common $\tau\in\{0,0.001,0.0025,0.005,0.01,0.02,0.035,0.05,0.10\}$.
All three policies receive the same tolerance at each plotted point. The primary
table instead uses its registered dataset-specific values. CSI-Bench requires
both retained macro-F1 and fall-recall lower bounds to exceed $-\tau$.
The plot summarizes the six public-data axes with equal axis weight for gain
and coverage, and counts harmful independent units over the same 46 units.

\begin{figure*}[t]
\centering
\includegraphics[width=0.98\textwidth]{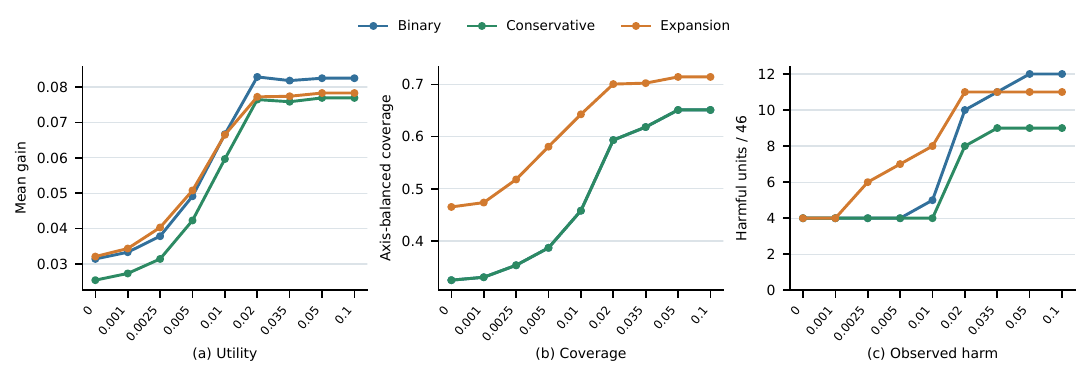}
\caption{Common-tolerance retrospective replay of three matched installation
policies across six public-data axes. Points are the discrete evaluated
values of $\tau$ on every horizontal axis, shown with equal spacing for readability.
Panels show (a) axis-balanced mean deployed macro-F1 gain, (b) axis-balanced
intervention coverage, and (c) the count of independent units with at least
one harmful installation among 46 units. All policies use the same $\tau$
within each point; this diagnostic does not replace the registered
dataset-specific operating points in Table~\ref{tab:primary}.}
\label{fig:tau_tradeoff}
\end{figure*}

Fig.~\ref{fig:tau_tradeoff} shows that loosening the retention budget raises
coverage but does not monotonically raise deployed gain. At $\tau=0.001$,
Expansion reaches 0.473 coverage and +0.0344 gain, versus Binary's 0.330
and +0.0333; both have four observed harmful units. At $\tau=0.005$,
Expansion still has a higher gain point estimate (+0.0508 versus +0.0492)
and higher coverage (0.581 versus 0.387), but has seven rather than four
harmful units. At $\tau=0.05$, Conservative records nine harmful units versus
Binary's 12 at equal 0.651 coverage, while Expansion reaches 0.714 coverage
with 11 harmful units. The $\tau=0.05$ and $0.10$ points coincide because no
additional action crosses a retention threshold in that range. These are
descriptive sensitivity results on previously exposed outcomes, not a new
selection of $\tau$ or a claim that the low-$\tau$ gain difference generalizes.

\subsection{Deployment Cost and Physical Case Study}
Soft installation stores and evaluates both maintained and candidate models. On
the representative 4TU random forest, median serving latency is 2.02$\times$ the
binary candidate-only path and serialized size is 1.99$\times$. On the Widar
CNN--GRU with an RTX 4060 Laptop GPU and batch size 256, serial soft serving takes
1.96$\times$ the binary latency. Two CUDA streams take 1.95$\times$, and the
serialized state is 2.00$\times$. Using two streams on one GPU therefore
preserves the cost of evaluating both models. In one 4TU gate episode, evaluating
five weights takes 222.10 ms median versus 44.49 ms for the binary endpoint, a
4.99$\times$ evidence-evaluation ratio. Candidate training is shared by all
policies.

We additionally replayed 30 recorded physical-CSI feature vectors through the
frozen physical adapter on a Raspberry Pi 3 Model B+ (four Cortex-A53
cores, 924 MiB usable RAM, Raspbian 10) running 64-bit Bookworm.
Candidate-only and equal-mixture serving were measured in separate fresh Python
processes, five per path, with five warm-ups and 100 batch-one inferences per
process. The median of the five run medians was 10.727 ms for candidate-only
serving and 15.873 ms for the equal mixture (1.48$\times$). Median whole-process
peak resident memory was 105,444 and 105,568 KiB, respectively. The candidate
object already embeds a maintained submodel, so the 124 KiB difference describes
this adapter and software stack rather than a general two-model memory cost.
Class predictions matched the workstation on all 30 rows, with probabilities
matching to six decimal places. These serving measurements exclude candidate
fitting, evidence scoring, CSI acquisition, and annotation turnaround.

In the physical collection, ESP32-S3 nodes generated packets and acquired CSI
on two receiver links, with a changed receiver geometry defining the maintenance
events. The physical CSI adapter reproduces the binary endpoint with zero numerical
metric difference and zero action mismatch. Three events all select
$\lambda=1$ under Binary, Conservative, and Expansion. Their mean deployed gain
is $+0.188$, with one harmful event among three. These events belong to one
participant--room--day campaign and provide a trajectory-level case study of a
full-candidate failure shared by all three policies.

\section{Discussion}
\subsection{Interpreting the Operating Modes}
RF-Repair converts checkpoint replacement into an explicit intervention-strength
decision. Binary installation provides the highest axis-balanced utility and
lowest computational cost. Conservative keeps Binary's coverage boundary and
records a lower harmful-unit point estimate, alongside lower utility and higher
serving cost; the harmful-unit-rate difference interval reaches zero. Expansion
raises coverage through eligible partial actions and has positive axis-level gain
point estimates on all six axes, including near-zero effects on CSI-Bench and
MM-Fi. These profiles make the deployment preference explicit: utility and cost
favor Binary, the observed harm point estimate favors Conservative, and
intervention coverage favors Expansion.

The results also identify the central statistical challenge. Installation
evidence transfers well on 4TU and moderately on Widar, so larger actions are
productive. Transfer is weaker on CSI-Bench and MM-Fi, where local evidence has
limited ability to rank target outcomes. The gap to the constrained target oracle and the
physical failure case point toward improved evidence representations and
calibration as the next source of progress.

\subsection{Evidence Scope and Next Evaluation}
The multi-dataset study characterizes operating points, axis heterogeneity,
component behavior, competing action controllers, and engineering cost across 46 independent units. The six
public-data axes supply the primary population units, and the physical campaign
adds a trajectory-level failure case. Five axes additionally retain the probability
records required for common-$\alpha$ and calibration analysis. CSI-Bench contributes
its protocol-specific primary controller outcomes to the six-axis aggregate.

The controller searches multiple actions on one installation partition. Its
bootstrap lower bounds quantify paired sampling variation for each evaluated
action. The joint-gate replay shows the operating consequence of extending this
qualification across the action family. RF-Repair retains substantially more
coverage, while the stricter gate contributes a lower-harm alternative. This
comparison defines a direct path for future confirmation using a frozen
selection-and-qualification split on new independent units.

The protocol also defines a direct path to prospective extension: select one
operating mode, action grid, retained-service tolerance, independent-unit
definition, and stopping rule, then apply that configuration to newly collected
units. Broader label-budget sensitivity and deep-model gate-time measurements
form the next engineering dimensions, extending the present action-quality and
serving-cost profile toward acquisition efficiency.

\section{Related Work}
This work frames RF sensing robustness as a deployment-time installation problem. 
This placement distinguishes RF-Repair from RF sensing backbones, adaptation methods, and general risk-control frameworks.

\subsection{RF Sensing and WiFi CSI HAR}
WiFi sensing has developed from early device-free localization and gesture recognition systems to deep-learning-based activity, tracking, and pose-estimation pipelines. Representative systems show that commodity WiFi can support whole-home gesture recognition, location-oriented activity identification, CSI-based activity monitoring, passive tracking, and cross-domain gesture recognition \cite{youssef2007devicefree,pu2013wisee,wang2014eeyes,wang2015carm,qian2017widar,zheng2019widar3}. Broader surveys summarize the signal-processing foundations, application landscape, and persistent robustness challenges of CSI sensing \cite{ma2019wificsisurvey,liu2020wirelesssurvey,miao2025wifiharsurvey}. Recent datasets such as MM-Fi, EHUNAM, and CSI-Bench further move the field toward multimodal, cross-scenario, and in-the-wild evaluation \cite{yang2023mmfi,yang2025ehunam,zhu2025csibench}. At the same time, WiFi-based pose and mesh recovery demonstrates that RF sensing can move beyond coarse labels toward structured human perception \cite{jiang2020wipose,yang2021rfidpose}. Deep neural networks improve CSI HAR by learning representations from amplitude, phase, Doppler, or spectrogram features, while self-supervised and lightweight HAR studies investigate representation learning, compression, and practical model design under limited labels \cite{xu2025sslhar,yang2025erpanet,zhang2026wispike}. These works strengthen the sensing model itself. RF-Repair complements them by selecting an evidence-qualified installation strength for a bounded candidate update.

\subsection{Generalization, Adaptation, and Update Control}
Domain shift is a central challenge in wireless sensing. General domain adaptation and domain generalization methods align source and target distributions or learn representations for unseen domains \cite{ganin2016dann,long2015dan,li2018dgadv,wang2021dgsurvey}. WiFi studies reduce user, location, device, and environment dependence through motion representations, meta-learning, self-training, collaborative learning, and explicit generalization objectives \cite{chen2023crossdomain,zheng2019widar3,ma2020metalearning,abuhoureyah2025selftraining,wang2024airfi,li2024caring,li2024federatedhar,zhou2025dgsense}. DATTA combines domain-adversarial training, source-statistics alignment, and resetting for online WiFi HAR adaptation \cite{strohmayer2026datta}. Environment monitoring can also provide an upstream signal that a deployment has changed \cite{yan2026freeenv}. These methods construct a stronger base or candidate model, or identify when maintenance may begin. RF-Repair controls the strength with which the resulting candidate enters the maintained service.

The closest adaptation work controls deployment-time learning. EATA filters unreliable or redundant unlabeled samples and uses a Fisher penalty to reduce forgetting \cite{niu2022eata}. SimATTA, HILTTA, and EATTA introduce sparse labels for active adaptation, hyper-parameter selection, or long-term supervision \cite{gui2024simatta,li2024hiltta,wang2025eatta}. TTAB shows that online adaptation depends strongly on model selection, batch order, and shift type \cite{zhao2023ttab}. Adversarial TTA studies malicious batch influence \cite{wu2023adversarialtta}, while backward-compatible updating reduces negative prediction flips by modifying the candidate \cite{schumann2024bcwi}. RF-Repair adds a downstream control layer that maps installation and retained-service evidence to deployment strength.

Selective classification trades prediction coverage for lower conditional risk \cite{geifman2017selective}. Learn-then-Test and conformal risk control calibrate predictive procedures to satisfy explicit risks under finite-sample assumptions \cite{angelopoulos2025ltt,angelopoulos2024crc}. Seldonian algorithms place high-confidence behavioral constraints on learning procedures \cite{thomas2019seldonian}. RF-Repair brings evidence-aware decision control to checkpoint-level intervention strength. It combines shifted-domain gain with retained-service compatibility, then makes the application preference part of the controller rather than an implicit threshold choice.

\section{Conclusion}
RF-Repair formulates post-deployment model repair as evidence-qualified soft
installation. It combines a discrete probability-mixture action space with a
positive installation-gain condition, a retained-service lower bound, and two
protocol-fixed operating modes. Conservative preserves the binary acceptance
boundary and adjusts intervention strength within it. Expansion admits eligible
partial actions to increase coverage. Binary checkpoint replacement appears as
the $\{0,1\}$ special case, enabling candidate-matched evaluation of the added
action space.

Across six WiFi CSI HAR shift axes, Binary obtains +0.082 axis-balanced deployed
gain at 0.581 axis-balanced coverage. Conservative records
eight rather than ten harmful independent units at the same coverage and obtains
+0.076 gain. Expansion raises axis-balanced coverage to 0.714, has positive gain point estimates on all six axes, and obtains
+0.078 gain with 11 harmful units. The harmful-unit-rate intervals include zero,
whereas Expansion's fixed-axis coverage interval excludes zero. Component,
sensitivity, calibration, and
cost analyses explain how these operating points arise and quantify the two-model
serving cost. Binary retains the highest mean utility and lowest serving cost.
Conservative and Expansion offer distinct harm- and coverage-oriented operating
choices. A stricter joint-qualification replay reduces harmful units on five axes
and pays a substantial coverage cost. RF-Repair therefore provides an auditable
deployment-strength controller for choosing among utility, coverage, harmful
change, and computation at maintenance time.

\begingroup
\renewcommand{\baselinestretch}{0.98}\selectfont
\let\rfoldthebibliography\thebibliography
\renewcommand{\thebibliography}[1]{\rfoldthebibliography{#1}\setlength{\itemsep}{-0.4pt}}
\bibliographystyle{IEEEtran}
\bibliography{references}
\endgroup

\end{document}